\documentclass[runningheads]{llncs}
\usepackage[T1]{fontenc}
\usepackage{graphicx}
\usepackage{booktabs}
\usepackage{listings}
\usepackage{amsmath,amssymb}
\usepackage{multirow}
\usepackage{comment}
\usepackage{amsmath}
\usepackage{newtxtext}
\usepackage[varvw]{newtxmath}
\usepackage{graphicx}
\begin{document}
\title{LE-Filter: Reimagining 3D Point Cloud Denoising through Bijective Latent Evolution}
\titlerunning{LE-Filter for Point Cloud Denoising}
\author{
Yang Meng\inst{1} \and
Shihao Qi\inst{2}\protect\footnotemark[1] \and
Yushi Li\inst{1}\protect\footnotemark[1] \and
Chao Xu\inst{3} \and
Yunzhe Wang\inst{4} \and
Dejun Zheng\inst{5} \and
Yushan Pan\inst{1}
}
\authorrunning{Meng et al.}
\institute{
Xi'an Jiaotong–Liverpool University, Suzhou, China\\
\email{Yang.Meng24@xjtlu.edu.cn}\\
\email{Yushi.Li@xjtlu.edu.cn}\\
\email{Yushan.Pan@xjtlu.edu.cn}
\and
The Hong Kong Polytechnic University, Hong Kong SAR, China\\
\email{24052653g@connect.polyu.hk}
\and
Tianjin University, Tianjin, China\\
\email{xuchao@tju.edu.cn}
\and
Suzhou Technology University, Suzhou, China\\
\email{yunzhe1991@mail.its.edu.cn}
\and
Zhijiang College of Zhejiang University of Technology, Hangzhou, China\\
\email{edwardchina@126.com}
}
\maketitle
\begingroup
\renewcommand\thefootnote{\*}
\footnotetext{Corresponding author.}
\endgroup

\begin{abstract}
Serving as the indispensable cornerstone of spatial perception, 3D point clouds are central to spatial perception, yet raw measurements are inevitably corrupted by noise that degrades geometric structure. Recent point-cloud denoising methods based on Invertible Neural Networks (INNs) perform filtering in latent space and provide an alternative to direct coordinate regression. However, their geometric guidance can become unreliable when local graph connectivity is distorted by severe noise, and commonly used point-set objectives such as Chamfer Distance may still permit uneven point distributions. To address these limitations, we propose LE-Filter, a dual-stream denoising framework that combines an invertible latent transformation engine with complementary geometric conditioning and Earth Mover’s Distance supervision. Specifically, a graph-free Local Geometric Encoder, stabilized by Geometric Affine Modules, captures local geometric cues, while a Relational Topology Aggregator models neighborhood relations. Their fused features condition the latent transformation, after which designated noise components are suppressed before inverse reconstruction. EMD is used as a one-to-one point-set matching objective for the reconstructed cloud. Experiments on the PUNet benchmark show that LE-Filter achieves competitive geometric accuracy while maintaining favorable point-distribution uniformity across different noise levels. Experiments on the PUNet benchmark show that LE-Filter achieves competitive geometric accuracy while maintaining favorable point-distribution uniformity across different noise levels.

\end{abstract}

\section{Introduction}

3D point clouds constitute the cornerstone of spatial perception, critically driving progress in embodied robotics and industrial automation by enabling reliable machine navigation and interaction in unstructured environments~\cite{wang2021trajectory,cui2021deep,schumann2021radarscenes}. Unlike traditional 2D images, point clouds provide direct geometric measurements of the physical world, allowing robotic systems to precisely perceive depth, scale, and topology~\cite{qi2017pointnet,qi2017pointnetplusplus,wang2019dgcnn}. However, raw point clouds collected from real-world sensors are inevitably corrupted by severe, heteroscedastic noise caused by hardware limitations and environmental interference~\cite{wang2025geometry,liu2025point}. Removing this noise while achieving high-fidelity point cloud denoising remains a major challenge for robust 3D vision and autonomous systems.

Traditional filtering heuristics and early deep learning methods have primarily focused on coordinate regression paradigms. For example, IterativePFN~\cite{iterativepfn} attempts to clean the data by iteratively predicting 3D displacement vectors, while PointCleanNet~\cite{rakotosaona2020pointcleannet} uses a two-stage network to classify outliers and project noisy points onto the underlying surface. Score-based denoising further refines this idea through iterative gradient guidance in Euclidean space~\cite{luo2021score}. However, under severe corruption, directly regressing spatial coordinates becomes increasingly challenging because prediction errors may accumulate during iterative geometric updates. 

Recently, latent-space denoisers based on invertible mappings have demonstrated that Invertible Neural Networks (INNs) provide a promising solution to point cloud restoration~\cite{mao2024denoising,ardizzone2018analyzing,dinh2017realnvp,kingma2018glow}. Their invertible transformation engines enable reversible feature encoding and decoding in the latent space. However, this promising paradigm introduces two new critical conflicts. First, these methods rely almost exclusively on GCNs to provide structural guidance for the latent space. Under extreme noise, local graph connectivity can become unreliable, making it difficult to distinguish scattered noise from sharp geometric structures and potentially degrading structural guidance. Second, commonly used point-set objectives such as Chamfer Distance (CD) permit multiple predicted points to share the same nearest-neighbor correspondence, which may contribute to point clustering and uneven surface distributions.

To address these fundamental limitations, we propose the Latent Evolution Filtering Network (LE-Filter). The model uses Local Geometric Encoder (LGE) to normalize the input 3D coordinates to capture a reliable geometric skeleton, while the Relational Topology Aggregator (RTA) preserves relational context through graph-based topology modeling~\cite{qi2017pointnet,wang2019dgcnn}. This dual-stream design provides complementary geometric and relational features to condition latent-space denoising under severe noise while preserving geometric structures. Additionally, Earth Mover's Distance (EMD) supervision provides one-to-one point-set matching between reconstructed and ground-truth point clouds, encouraging a more uniform point distribution.

The primary contributions of this paper are summarized as follows:
\begin{itemize}
\item We propose LE-Filter, a dual-stream point cloud denoising framework that combines Earth Mover's Distance optimal transport supervision with complementary graph-free geometric and graph-based relational representations.
\item We introduce a latent evolution framework that employs invertible transformations for latent encoding and decoding, followed by latent noise suppression and EMD-based one-to-one point-set supervision for reconstruction.
\item We introduce a dual-mechanism architecture that pairs a graph-free residual MLP encoder with GNN-based conditioning to extract complementary geometric features, augmented by a latent filtering mechanism that resolves the trade-off between aggressive noise suppression and feature fidelity.
\end{itemize}
\section{Related Work}

\subsection{Spatial Coordinate Regression for Point Cloud Denoising}
Before the recent wave of deep denoisers, point cloud optimization methods had already been explored for sparse Structure-from-Motion (SfM) reconstructions~\cite{liyushi2,liyushi1}. Early deep learning approaches for restoring raw noisy point clouds then primarily relied on spatial coordinate regression, which aims to directly predict and apply point-wise displacement vectors~\cite{wang2021trajectory,cui2021deep,schumann2021radarscenes}. PointCleanNet introduces a two-stage architecture to first classify outliers and then project the remaining points onto the underlying surface~\cite{rakotosaona2020pointcleannet}. Unsupervised denoising methods further learn to clean corrupted point sets without direct point-wise supervision~\cite{hermosilla2019total}. Later, score-based denoising models the noise distribution and uses iterative gradient guidance to relocate points toward the clean surface~\cite{luo2021score}. Recently, IterativePFN refines this process by incrementally updating 3D displacement vectors in Euclidean space~\cite{iterativepfn}.

Despite their effectiveness under mild perturbations, directly regressing spatial coordinates is fundamentally ill-posed under severe noise. The additive update mechanism in Euclidean space is mathematically non-invertible. Consequently, any prediction errors made in the early stages of displacement are permanently baked into the geometry, causing irreversible geometric drift and the loss of fine details.

\subsection{Latent Space and Invertible Network-based Denoising}
To address the irreversible nature of spatial regression, recent methods shift the denoising process into the latent space~\cite{mao2024denoising,ardizzone2018analyzing}. Normalizing flows formulate restoration as a distribution alignment problem through invertible transformations~\cite{dinh2017realnvp,kingma2018glow}. For point clouds, conditional invertible flows and latent-space denoisers use this principle to disentangle noise from clean structure while preserving reversibility~\cite{stypulkowski2019conditional,mao2024denoising}. More generally, Invertible Neural Networks (INNs) provide a bijective, information-preserving framework that separates structural and stochastic factors in high-dimensional spaces~\cite{ardizzone2018analyzing}.

While INNs offer a mathematically rigorous approach to preserving data, existing latent paradigms reveal two critical flaws. First, they supervise the network using the Chamfer Distance (CD). Because CD is a multi-to-one metric that allows multiple points to map to a single target, it fundamentally conflicts with the strict one-to-one bijective structure of INNs, resulting in severe point clumping and uneven surface distributions. Second, these methods rely almost entirely on GCNs for structural guidance. Under extreme noise, local graph connectivity irreversibly collapses, leading the network to confuse scattered noise with sharp edges and causing the geometric guidance to fail.

To resolve these fundamental bottlenecks, we propose LE-Filter. By adopting the Earth Mover's Distance as the primary supervision, our method enforces a strict one-to-one transport constraint that naturally aligns with the bijective topology of INNs. Furthermore, we introduce a decoupled dual-stream architecture that pairs a graph-free Local Geometric Encoder with a Relational Topology Aggregator informed by point-wise and graph-based representations~\cite{qi2017pointnet,wang2019dgcnn}. This design reliably captures the true geometric skeleton even when local graphs collapse, ensuring uniform point distribution and high geometric fidelity under severe noise conditions.
\section{Method}
\begin{figure}[htbp]
    \centering
    \includegraphics[width=0.9\linewidth]{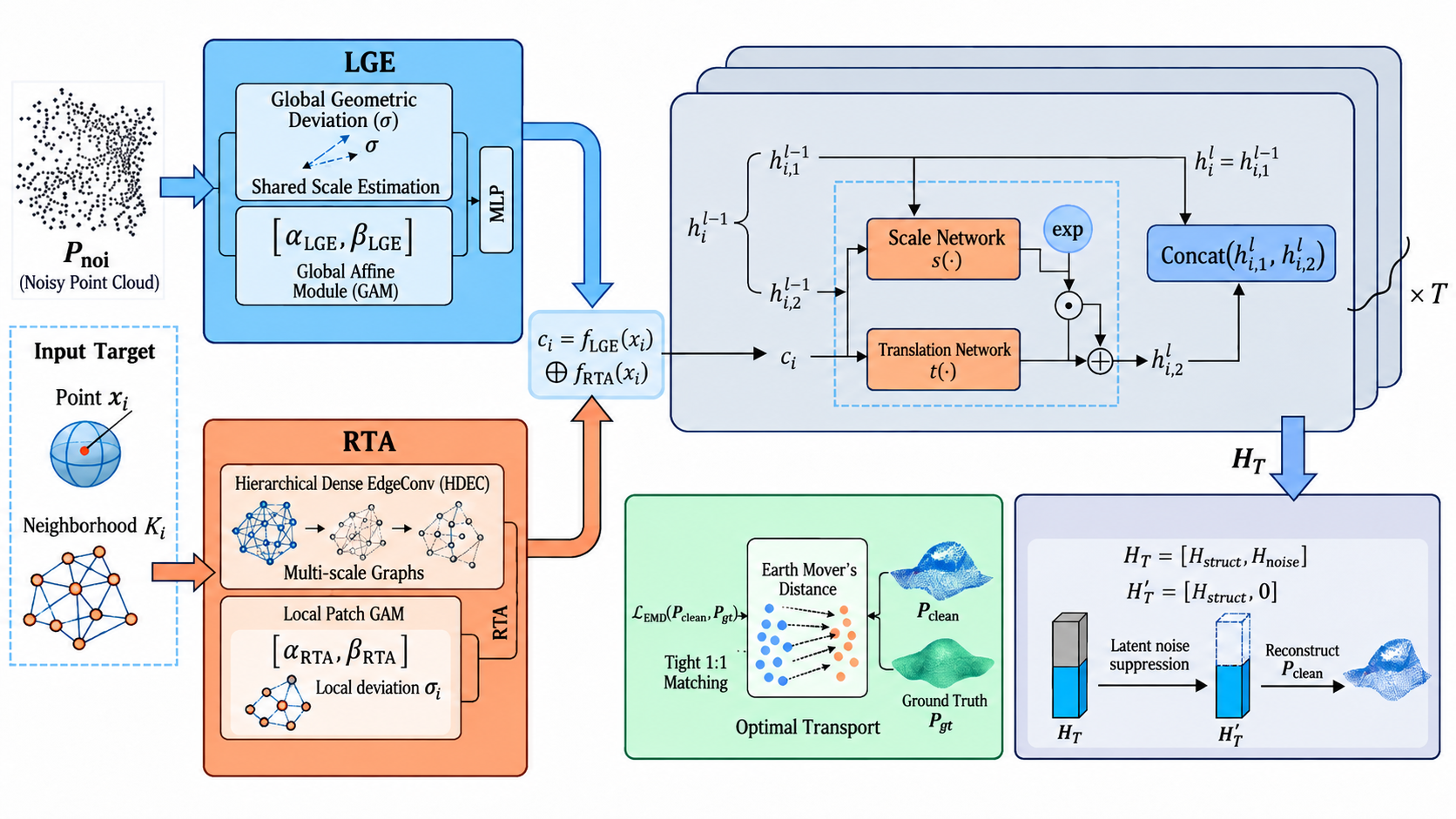}
    \caption{Overall Architecture}
    \label{fig:Atchitecture}
\end{figure}

In this section, we present the structural design and implementation of the Latent Evolution Filtering Network (LE-Filter). The core premise of our framework is that the quality of latent noise separation inherently depends on the robustness of the conditioning signals used to guide the invertible transformations. To achieve this, LE-Filter consists of a \textbf{Decoupled Dual-Stream Architecture} in Section \ref{subsec:dual-stream}, while the restoration process is optimized using \textbf{Latent Noise Suppression and EMD-based Supervision} in Section \ref{subsec:loss_function}. The overall architecture of the proposed LE-Filter is illustrated in Figure \ref{fig:Atchitecture}.

\subsection{Decoupled Dual-Stream Architecture}\label{subsec:dual-stream}
Latent-space denoising with invertible mappings projects raw point clouds into a high-dimensional representation through a series of reversible transformations~\cite{mao2024denoising,ardizzone2018analyzing}. Meanwhile, graph-based point-cloud encoders capture neighborhood connectivity for dimensional augmentation and structural context~\cite{wang2019dgcnn,qi2017pointnetplusplus}. However, under severe noise, graph-based neighborhood relations can become unreliable, causing structural and noise-related features to interfere during message propagation and consequently degrading the conditioning signals used for restoration.
To address this limitation, the proposed framework introduces a decoupled dual-stream architecture that extracts local geometric and relational topological features in parallel as complementary conditioning signals for latent-space transformation.

\subsubsection{Local Geometric Encoder (LGE)}
The primary objective of the Local Geometric Encoder is to extract local geometric cues without relying on graph-based message propagation. It processes the raw input coordinates of a target point $x_i$ and its local neighborhood $K_i$ to extract point-wise geometric features without performing message propagation over corrupted neighborhood graph edges, following the point-wise MLP philosophy used in point-cloud representation learning~\cite{qi2017pointnet}. 

For a query point $x_i$ with neighborhood $K_i$, the LGE first computes a shared global geometric deviation:
\begin{equation}
\sigma =
\sqrt{
\frac{1}{N|K_i|\,3}
\sum_{i=1}^{N}\sum_{x_j\in K_i}
\|x_j-x_i\|_2^2+\epsilon
}.
\end{equation}
The neighborhood coordinates are then normalized and affine-transformed as
\begin{equation}
\hat{x}_j =
\alpha_{\mathrm{LGE}}
\odot
\frac{x_j-x_i}{\sigma+\epsilon}
+
\beta_{\mathrm{LGE}},
\end{equation}
where \(\alpha_{\mathrm{LGE}},\beta_{\mathrm{LGE}}\in\mathbb{R}^3\) are learnable scaling and shifting parameters, and \(\epsilon\) is a small constant for numerical stability. This global normalization reduces variation across local neighborhoods and stabilizes subsequent point-wise feature extraction. The LGE therefore provides geometry-aware conditioning without relying on graph propagation.

\subsubsection{Relational Topology Aggregator (RTA)}
To improve model sensitivity to fine-grained structural details and explicitly preserve local geometric relations, the Relational Topology Aggregator operates in parallel to the LGE to capture local connectivity patterns. While the LGE extracts point-wise geometric cues, the RTA operates on local proximity graphs to capture neighborhood-dependent relational structures.

For each query point $x_i$, the RTA uses an independent local Geometric Affine Module. The local geometric deviation is computed as
\begin{equation}
\sigma_i =
\sqrt{
\frac{1}{|K_i|\,3}
\sum_{x_j\in K_i}
\|x_j-x_i\|_2^2+\epsilon
}.
\end{equation}
The local coordinates are normalized as
\begin{equation}
\tilde{x}_j =
\alpha_{\mathrm{RTA}}
\odot
\frac{x_j-x_i}{\sigma_i+\epsilon}
+
\beta_{\mathrm{RTA}},
\end{equation}
where $\alpha_{\mathrm{RTA}},\beta_{\mathrm{RTA}}\in\mathbb{R}^{3}$ are learnable parameters.
The normalized local coordinates are subsequently processed by a Hierarchical Dense EdgeConv (HDEC) network. The HDEC constructs a \(k\)-nearest-neighbor graph from the normalized coordinates and keeps the graph connectivity fixed across subsequent EdgeConv layers. Dense connections concatenate features from preceding layers to preserve multi-level relational information~\cite{wang2019dgcnn}.

\begin{figure}[t]
  \centering
    \includegraphics[width=\linewidth, trim={1.0cm 0cm 1.0cm 0cm}, clip]{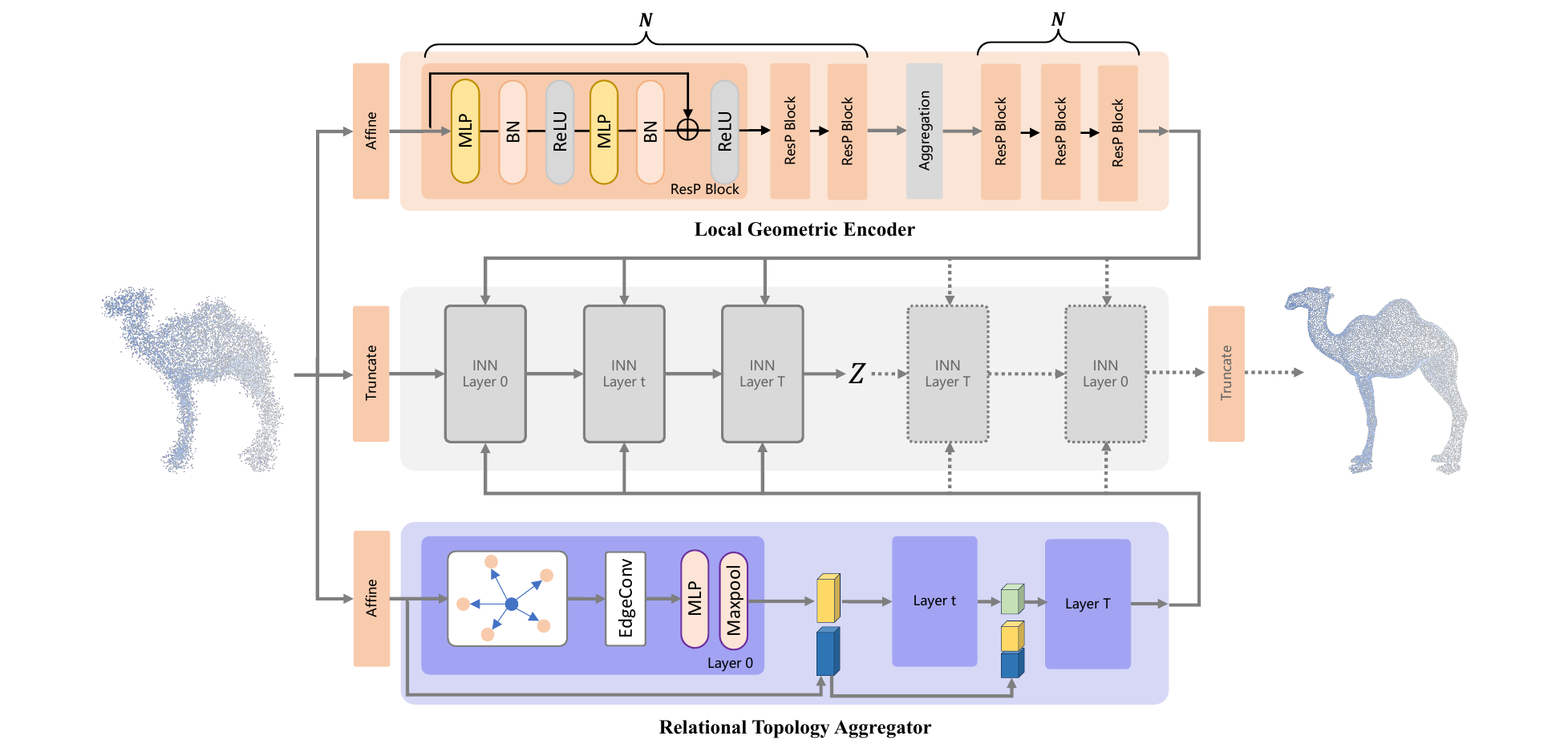}
  \caption{The overall architecture of LE-Filter. The framework features a parallel decoupling strategy where the primary Invertible Engine evolves raw coordinates guided by dual-stream perception. Solid arrows denote the forward latent transformation, while dashed arrows indicate the inverse reconstruction path. The LGE and RTA provide complementary conditioning features to the invertible transformation engine.}
  \label{fig:network-arch}
\end{figure}

\subsubsection{Cascaded Invertible Engine}
The stable geometric base extracted by the LGE and the sharp topological edges captured by the RTA are fused to form a comprehensive condition vector. After that, the dual-stream features are then concatenated along the feature dimension to form the complete conditional guidance code $c_i \in \mathbb{R}^{D_c}$ for each point:
\begin{equation}
c_i = f_{\text{LGE}}(x_i) \oplus f_{\text{RTA}}(x_i)
\end{equation}
where \(D_c\) denotes the dimensionality of the concatenated conditioning feature. Let \(h_i^{(l-1)}=[h_{i,1}^{(l-1)},h_{i,2}^{(l-1)}]\) denote the channel-wise partition of the latent representation entering the \(l\)-th coupling layer.
This explicitly formulated guidance code $c_i$ conditions the \(l\)-th affine coupling layer to transform the latent representation as follow:
\begin{align}
h_{i,1}^{(l)} &= h_{i,1}^{(l-1)} \\
h_{i,2}^{(l)} &= h_{i,2}^{(l-1)} \odot \exp\left(s_l\left(h_{i,1}^{(l-1)}, c_i\right)\right) + t_l\left(h_{i,1}^{(l-1)}, c_i\right)
\end{align}
For a fixed conditioning feature $c_i$, the transformation can be analytically inverted as
\begin{align}
h_{i,1}^{(l-1)} &= h_{i,1}^{(l)}, \\
h_{i,2}^{(l-1)} &=
\left[
h_{i,2}^{(l)}
-
t_l\left(h_{i,1}^{(l)},c_i\right)
\right]
\odot
\exp\left(
-s_l\left(h_{i,1}^{(l)},c_i\right)
\right).
\end{align}
The same conditioning feature \(c_i\) is used in the corresponding forward and inverse transformations. The affine coupling transformation has a triangular Jacobian and is therefore analytically invertible for a fixed conditioning feature \(c_i\), following the affine-coupling designs used in RealNVP, Glow, and invertible neural networks~\cite{dinh2017realnvp,kingma2018glow,ardizzone2018analyzing}. 

\subsection{Latent Noise Suppression and EMD Supervision}\label{subsec:loss_function}
At the end of the \(T\)-stage transformation, the latent representation \(H_T\) is partitioned into retained structural channels \(H_{\mathrm{struct}}\) and designated noise channels \(H_{\mathrm{noise}}\). Before inverse reconstruction, LE-Filter suppresses \(H_{\mathrm{noise}}\) while preserving \(H_{\mathrm{struct}}\), following the latent-space separation paradigm in reversible representation learning~\cite{kingma2013auto}. Let \(f_\theta=f_T\circ\cdots\circ f_1\) denote the complete invertible transformation composed of the \(T\) affine coupling layers.

\subsubsection{Latent Noise Suppression}
During denoising, the designated noise channels are set to zero while the retained structural channels remain unchanged:
\begin{align}
    H'_T &= \operatorname{Concat}(H_{\mathrm{struct}}, 0) \\
    P_{\mathrm{clean}} &= f_\theta^{-1}(H'_T; c).
\end{align}
This channel suppression is a non-injective and therefore non-invertible operation. The resulting latent representation is subsequently passed through the inverse of the invertible transformation engine for reconstruction.

\subsubsection{Earth Mover's Distance}

Although the masking operator internally removes noise, proper external supervision on the output \(P_{clean}\) is necessary to guide the network to learn this decoupling process and avoid the previously discussed point clustering phenomenon. 

To address this, the physical architecture of the invertible network is decoupled from the heavy likelihood modeling. The reconstruction loss is applied directly in the point-coordinate space rather than through likelihood-based training. In our implementation, EMD is used as the spatial reconstruction objective. Simultaneously, the supervision signal is established directly on the Optimal Transport problem in the physical data space. Under this framework, the model discards the Chamfer Distance (CD), which allows many-to-one mapping, and instead adopts the Earth Mover’s Distance as the primary point-set reconstruction objective.

\begin{equation}
 \mathcal{L}_{\mathrm{EMD}}(P_{\mathrm{clean}},P_{\mathrm{gt}})
=
\min_{\phi \in \Pi(P_{\mathrm{clean}},P_{\mathrm{gt}})}
\sum_{x\in P_{\mathrm{clean}}}
\|x-\phi(x)\|_2,   
\end{equation}
where \(\Pi(P_{\mathrm{clean}},P_{\mathrm{gt}})\) denotes the set of bijections between the two equal-cardinality point sets. The bijectivity here refers specifically to the one-to-one assignment used to compute EMD between two finite point sets. Each reconstructed point is matched to one distinct ground-truth point under the optimal assignment. This point-set correspondence should not be interpreted as making the overall noisy-input-to-denoised-output mapping bijective.

Compared with nearest-neighbor-based matching, the one-to-one transport constraint discourages multiple reconstructed points from being assigned to the same target point, which can help reduce point clustering and promote a more even spatial distribution.
\section{Result}
\subsection{Setup}

\subsubsection{Dataset and Evaluation Protocol}
The proposed framework is evaluated on the standard PUNet dataset, aligning with the experimental protocols of recent state-of-the-art methods such as IterativePFN~\cite{iterativepfn}, latent-space invertible denoising~\cite{mao2024denoising}, and score-based denoising~\cite{luo2021score}. During training, 40 meshes are utilized to generate point clouds at 10K and 50K resolutions, which are subsequently corrupted by Gaussian noise with standard deviations ranging from 0.1 to 0.2 of the bounding sphere radius. For evaluation, 20 unseen meshes are sampled at identical resolutions and perturbed with specific noise levels of 0.1, 0.2, and 0.25 to rigorously assess algorithmic robustness under varying interference conditions.

\subsubsection{Data Preprocessing and Inference Strategy}
Prior to processing, all global point clouds are spatially normalized into a unit sphere. To facilitate efficient local feature extraction, each point cloud is partitioned into overlapping patches of 1K points using Farthest Point Sampling (FPS) followed by $k$-nearest neighbor grouping. During the inference phase, the framework adopts the patch stitching strategy introduced by IterativePFN~\cite{iterativepfn}, wherein points situated closer to their respective patch centers are assigned higher aggregation weights when merging overlapping regions back into a complete global point cloud.

\subsubsection{Implementation Details and Model Configurations}
The framework is implemented using PyTorch 2.4.0 with CUDA 12.4, and all training is executed on NVIDIA RTX 4090 GPUs for 40 epochs using the Adam optimizer at a learning rate of $2 \times 10^{-3}$. The model set up a cascaded Version featuring three denoising modules (10 invertible transformations per module, $D_a = 32$, 1.4M parameters). Furthermore, the model explicitly generates intermediate states between the noisy input and the ground truth to provide additional step-wise supervision.

\subsection{Quantitative Results}
\begin{table*}[htbp]
\centering
\caption{Denoising results on PUNet (10K points). CD and P2M are multiplied by $10^5$.}
\begin{tabular*}{\textwidth}{@{\extracolsep{\fill}}c|cc|cc|cc@{}}
\hline
\multirow{2}{*}{Method} & \multicolumn{2}{c|}{1\% noise} & \multicolumn{2}{c|}{2\% noise} & \multicolumn{2}{c}{2.5\% noise} \\
 & CD & P2M & CD & P2M & CD & P2M \\
\hline
Method & \multicolumn{2}{c|}{1\% noise} & \multicolumn{2}{c|}{2\% noise} & \multicolumn{2}{c}{2.5\% noise} \\
 & CD & P2M & CD & P2M & CD & P2M \\
\hline
Noisy & 36.9 & 16.03 & 79.39 & 47.72 & 105.02 & 70.03 \\
PCN~\cite{rakotosaona2020pointcleannet} & 36.86 & 15.99 & 79.26 & 47.59 & 104.86 & 69.87 \\
GPDNet~\cite{pistilli2020learning} & 23.1 & 7.14 & 42.84 & 18.55 & 58.37 & 30.66 \\
DMRDenoise~\cite{luo2020differentiable} & 47.12 & 21.96 & 50.85 & 25.23 & 52.77 & 26.69 \\
PD-flow~\cite{stypulkowski2019conditional} & 21.26 & 6.74 & 32.46 & 13.24 & 36.27 & 17.02 \\
Score~\cite{luo2021score} & 25.22 & 7.54 & 36.83 & 13.8 & 42.32 & 19.04 \\
Pointfilter~\cite{zhang2020pointfilter} & 24.61 & 7.3 & 35.34 & 11.55 & 40.99 & 15.05 \\
Invertible~\cite{mao2024denoising} & \underline{18.25} & \underline{4.96} & \textbf{25.67} & \underline{8.24} & \underline{28.49} & 10.34 \\ 
IterativePFN~\cite{iterativepfn} & 20.56 & 5.01 & 30.43 & 8.45 & 33.52 & 10.45 \\
\hline
\textbf{Ours} & \textbf{17.36} & \textbf{4.90} & \underline{26.13} & \textbf{7.68} & \textbf{27.22} & \textbf{9.69} \\
\hline
\end{tabular*}
\label{tab:10k_results}
\end{table*}
Table \ref{tab:10k_results} and Table \ref{tab:50k_results} summarize the quantitative denoising results on the PUNet dataset at 10K and 50K point resolutions, respectively, evaluated across 1\%, 2\%, and 2.5\% noise levels. It is observed that the proposed LE-Filter consistently outperforms existing state-of-the-art baselines, particularly under severe noise conditions and high point densities. Specifically, at the 50K resolution with 2.5\% extreme noise, our model achieves the lowest Chamfer Distance (CD) of 8.77 and Point-to-Mesh (P2M) distance of 5.86, representing a distinct improvement over the next best baseline, Invertible (CD 9.18, P2M 5.92).

In denoising behavior, the model's consistent superiority in high-noise scenarios (2.5\%) demonstrates the efficacy of the decoupled dual-stream architecture described in Section~\ref{subsec:dual-stream}. The quantitative gains indicate that the Local Geometric Encoder (LGE) effectively regularizes geometry and prevents structural collapse under heavy noise. Because this extraction process remains independent of neighborhood multi-hop propagation, it provides a stable low-frequency geometric representation to suppress high-frequency noise. In parallel, the Relational Topology Aggregator (RTA) captures high-frequency topological structures through local graph relations. The fusion of these modules successfully preserves sharp geometric features without confusing them with severe spatial perturbations.

\begin{table*}[htbp]
\centering
\caption{Denoising results on PUNet (50K points). CD and P2M are multiplied by $10^5$.}
\begin{tabular*}{\textwidth}{@{\extracolsep{\fill}}c|cc|cc|cc@{}}
\hline
\multirow{2}{*}{Method} & \multicolumn{2}{c|}{1\% noise} & \multicolumn{2}{c|}{2\% noise} & \multicolumn{2}{c}{2.5\% noise} \\
 & CD & P2M & CD & P2M & CD & P2M \\
\hline
Noisy & 18.69 & 12.82 & 50.48 & 41.36 & 72.49 & 62.03 \\
PCN & 11.03 & 6.46 & 19.78 & 13.7 & 32.03 & 24.86 \\
GPDNet & 10.49 & 6.35 & 32.88 & 25.03 & 50.85 & 41.34 \\
DMRDenoise & 12.05 & 7.62 & 14.43 & 9.7 & 16.96 & 11.9 \\
PD-flow & 6.51 & 4.16 & 12.7 & 9.21 & 18.74 & 14.26 \\
Score & 7.16 & 4.0 & 12.89 & 8.33 & 14.45 & 9.58 \\
Pointfilter & 7.58 & 4.32 & 9.07 & 5.07 & 10.99 & 6.29 \\
Invertible & \underline{4.96} & \underline{3.06} & \underline{7.06} & 4.47 & \underline{9.18} & 5.92 \\
IterativePFN & 6.05 & 3.02 & 8.03 & 4.36 & 10.15 & 5.88 \\
\hline
\textbf{Ours} & \textbf{4.75} & \textbf{2.94} & \textbf{6.51} & \textbf{4.31} & \textbf{8.77} & \textbf{5.86} \\
\hline
\end{tabular*}
\label{tab:50k_results}
\end{table*}

A detailed analysis of the performance metrics reveals a specific trade-off: while our model exhibits a marginal compromise in CD at the 10K resolution with 2\% noise (26.13 versus Invertible's 25.67), it maintains the lowest P2M error (7.68) in the same setting. This specific behavior directly reflects the objective design in Section~\ref{subsec:loss_function}. By discarding the Chamfer Distance, which allows many-to-one mapping, in favor of Earth Mover's Distance (EMD) as the spatial supervision function, the network avoids artificially minimizing the CD metric through boundary point clustering. Importantly, strong CD/P2M alone does not guarantee high-quality point distributions; methods trained with nearest-neighbor supervision can suffer from point clumping. Our bijective design with EMD-based supervision mitigates this issue, which is further validated by the uniformity comparisons in Table~\ref{tab:uniformity}.

\subsection{Uniformity Evaluation}

\begin{table}[t]
\centering
\caption{\textbf{Uniformity Comparison} of different methods on 10K points under various Gaussian noise scales. The uniformity is estimated in the local area of different radii $p$, and all results are multiplied by 10 for better visualization. The best results are highlighted in \textbf{bold}.}
\label{tab:uniformity}
\setlength{\tabcolsep}{10pt}
\begin{tabular}{@{}ccccccc@{}}
\toprule
\multirow{2}{*}{Noise} & \multirow{2}{*}{Methods} & \multicolumn{5}{c}{Uniformity for different $p$} \\ \cmidrule(l){3-7} 
 &  & 0.4\% & 0.6\% & 0.8\% & 1.0\% & 1.2\% \\ \midrule
\multirow{4}{*}{1\%} & Score & 1.128 & 1.448 & 1.795 & 2.168 & 2.579 \\
 & PD-flow  & 0.346 & 0.474 & 0.597 & 0.745 & 0.925 \\
 & IterativePFN  & 0.583 & 0.711 & 0.815 & 0.954 & 1.154 \\
 & \textbf{Ours} & \textbf{0.136} & \textbf{0.184} & \textbf{0.268} & \textbf{0.394} & \textbf{0.484} \\ \midrule
\multirow{4}{*}{2\%} & Score & 1.951 & 2.401 & 2.886 & 3.422 & 4.008 \\
 & PD-flow & 0.879 & 1.147 & 1.467 & 1.789 & 2.154 \\
 & IterativePFN & 1.042 & 1.161 & 1.331 & 1.531 & 1.800 \\
 & \textbf{Ours} & \textbf{0.224} & \textbf{0.423} & \textbf{0.465} & \textbf{0.509} & \textbf{0.644} \\ \midrule
\multirow{4}{*}{2.5\%} & Score & 2.153 & 2.615 & 3.113 & 3.652 & 4.202 \\
 & PD-flow & 1.099 & 1.392 & 1.715 & 2.061 & 2.474 \\
 & IterativePFN & 1.016 & 1.025 & 1.163 & 1.332 & 1.580 \\
 & \textbf{Ours} & \textbf{0.258} & \textbf{0.402} & \textbf{0.582} & \textbf{0.773} & \textbf{0.788} \\ \bottomrule
\end{tabular}
\end{table}

Beyond pure geometric accuracy, the distribution quality of the denoised point cloud is crucial for downstream tasks. We evaluate the uniformity of the points produced by LE-Filter using the disk-based uniformity metric. As reported in Table~\ref{tab:uniformity}, we compare our method with several state-of-the-art baselines under Gaussian noise scales ranging from 1.0\% to 2.5\%.

The results demonstrate that LE-Filter consistently achieves the lowest uniformity scores across all tested radii $p$. Specifically, under 1.0\% noise, our method improves the uniformity by over 60\% compared to the second-best baseline. Even as the noise level increases to 2.5\%, LE-Filter maintains a highly regular distribution, whereas score-based methods suffer from significant point clustering on the manifold.

The superior performance of LE-Filter can be attributed to our Invertible Evolution Engine, which performs bijective mapping on raw coordinates. Unlike regression-based methods that may map multiple noisy points to a single "average" clean position, our invertible pipeline preserves the density information of the original point cloud while effectively excising noise in the latent space. This ensures that the denoised outputs are not only close to the ground truth surface but also exhibit a visually pleasing and functionally robust point distribution.

\subsection{Qualitative Result}
\begin{figure}[htbp]
    \centering
    \includegraphics[width=1.0\linewidth]{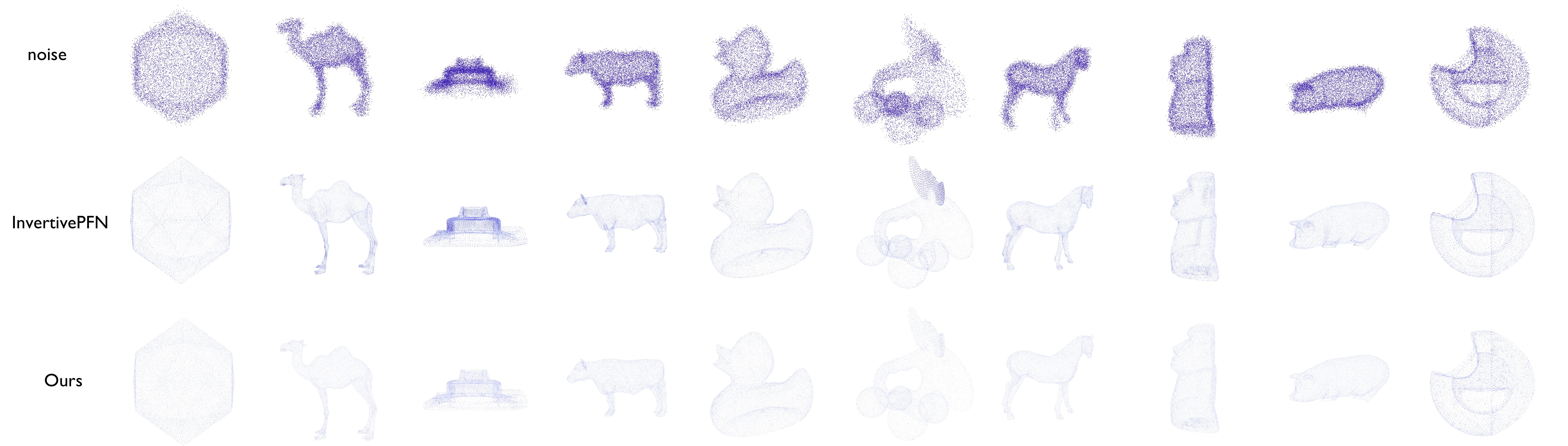}
    \caption{Qualitative Result}
    \label{fig:Qualitative_Result}
\end{figure}

Fig.~\ref{fig:Qualitative_Result} shows additional qualitative comparisons on PUNet (10K points, $2\%$ Gaussian noise). Rows correspond to noise, Invertible, and Ours.

Our method is capable of producing the cleanest point clouds with minimal error distribution. Compared to other methods, it better preserves sharp edges and thin structures. Additionally, the denoised points exhibit a more uniform distribution across the surface, avoiding clustering and over-smoothing artifacts.

\subsection{Ablation Study}

\begin{figure}[ht]
    \centering
    \includegraphics[width=0.9\linewidth]{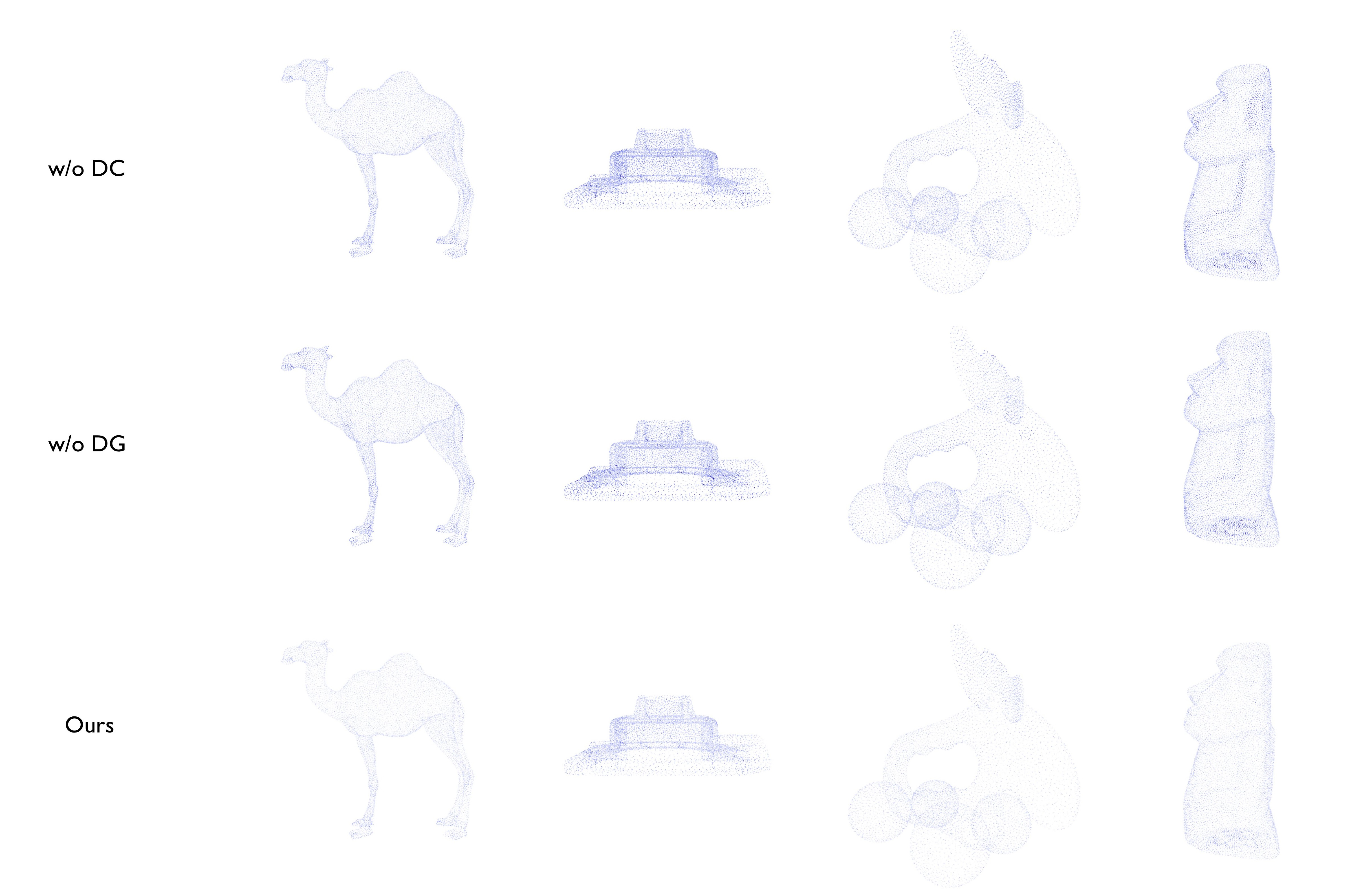}
    \caption{Qualitative comparisons for ablation variants on PUNet.}
    \label{fig:ablation_qualtative}
\end{figure}

To validate the necessity of our core architectural designs, we conduct comprehensive ablation studies on the PUNet dataset (10K points) across various noise levels (1\%, 2\%, and 2.5\%). Using our lightweight model as the baseline, we isolate and modify individual components to evaluate their direct impact on geometric fidelity. The evaluated variables are consolidated into three main categories: (1) \textit{Dual-Stream Perception Frontend} (LGE and independent GAM), (2) \textit{Relational Topology Aggregation} (HDEC, dense connections, and dynamic graphs), and (3) \textit{Invertible Engine Parameters} (evolution depth and latent capacity). The quantitative results are summarized in Table~\ref{tab:merged_ablation}. Meanwhile, Fig.~\ref{fig:ablation_qualtative} provides qualitative ablation comparisons. Rows correspond to two ablation variants and our full model.

\begin{table}[htbp]
\centering
\small  
\setlength{\tabcolsep}{4pt}  
\caption{Ablation study of different architectural components on the PUNet dataset (10K points). CD and P2M distances are multiplied by $10^5$. The best results are highlighted in \textbf{bold}.}
\label{tab:merged_ablation}
\resizebox{0.9\columnwidth}{!}{
\begin{tabular}{@{}l|cc|cc|cc@{}}
\toprule
\multirow{2}{*}{Ablation Variant} & \multicolumn{2}{c|}{1\% noise} & \multicolumn{2}{c|}{2\% noise} & \multicolumn{2}{c}{2.5\% noise} \\
\cmidrule(lr){2-7}
& CD & P2M & CD & P2M & CD & P2M \\
\midrule
\multicolumn{7}{l}{\textit{Dual-Stream Perception}} \\
\midrule
w/o LGE & 24.12 & 9.45 & 35.66 & 14.28 & 46.80 & 21.33 \\
w/o Indep. GAM & 19.05 & 5.42 & 27.18 & 8.95 & 30.55 & 11.42 \\
\midrule
\multicolumn{7}{l}{\textit{Relational Topology Aggregation}} \\
\midrule
w/o HDEC & 25.93 & 10.36 & 38.85 & 16.45 & 50.11 & 24.56 \\
w/o DC (Dense Connection) & 19.21 & 5.26 & 26.85 & 9.23 & 29.86 & 10.86 \\
w/o DG (Dynamic Graph) & 18.76 & 5.18 & 26.98 & 9.12 & 30.24 & 10.86 \\
\midrule
\multicolumn{7}{l}{\textit{Invertible Evolution \& Latent Capacity}} \\
\midrule
1-inv-layer & 23.01 & 7.95 & 34.74 & 13.56 & 43.66 & 20.04 \\
6-inv-layers & 18.38 & 4.94 & 25.89 & 8.31 & 29.38 & 10.79 \\
8dim-Aug & 18.59 & 5.13 & 26.32 & 8.63 & 29.78 & 11.09 \\
64dim-Aug & 18.38 & 5.12 & \textbf{25.75} & 8.49 & 29.13 & 10.51 \\
\midrule
\textbf{Ours} & \textbf{17.36} & \textbf{4.90} & 26.13 & \textbf{7.68} & \textbf{27.22} & \textbf{9.69} \\
\bottomrule
\end{tabular}%
}
\end{table}

\subsubsection{Effectiveness of Dual-Stream Perception and Topology:} Removing either the Local Geometric Encoder (w/o LGE) or the Hierarchical Dense EdgeConv (w/o HDEC) causes the largest performance degradation across all noise levels, with the effect becoming more pronounced under 2.5\% noise. This confirms the complementary roles of point-wise geometric encoding and relational topology modeling. The larger degradation under stronger perturbation further indicates that the two branches become increasingly important as the input geometry becomes more severely corrupted. Removing the independent GAMs, dense connections, or dynamic graph construction also consistently degrades CD and P2M performance, indicating that these components provide additional benefits for preserving geometric fidelity under increasing noise.

\subsubsection{Impact of Latent Evolution Depth and Capacity:} Reducing the invertible engine to a single layer causes a substantial deterioration in both CD and P2M, demonstrating that sufficient transformation depth is important for latent-space denoising. Increasing the depth to six layers substantially improves performance, although the gains are not strictly monotonic across all metrics; notably, the six-layer variant achieves a slightly lower CD at 2\% noise than the full model. Similarly, increasing latent capacity improves performance over the 8-dimensional setting, with the 64-dimensional variant achieving the best CD at 2\% noise. Nevertheless, the full configuration provides the most consistent overall performance across noise levels and evaluation metrics.

\section{Conclusion}

In this work, we presented the Latent Evolution Filtering Network (LE-Filter), fundamentally challenging the conventional paradigm of direct coordinate regression in point cloud denoising. By reformulating noise removal as a bijective latent signal disentanglement problem, we successfully circumvent the irreversible structural collapse that typically plagues spatial regression models under severe noise. Our framework leverages a decoupled dual-stream architecture to explicitly isolate robust low-frequency geometric skeletons from high-frequency topological details. Crucially, by integrating an invertible transformation engine with Earth Mover's Distance (EMD) supervision, LE-Filter enforces a strict one-to-one spatial mapping. This theoretically guarantees highly uniform point distributions and eradicates the severe point-clumping artifacts prevalent in prior methods.

This conceptual shift from spatial correction to latent filtering establishes a mathematically principled foundation for 3D geometry-aware learning. These results demonstrate the effectiveness of LE-Filter under synthetic Gaussian noise on the PUNet benchmark. Evaluation under real-world sensor noise remains an important direction for future work. While the current reliance on patch-based processing presents limitations in global context modeling, future research will explore fully end-to-end global architectures and extend this latent evolution mechanism to temporal dynamic point sequences. Ultimately, harnessing the information-preserving power of invertible latent spaces offers a transformative pathway toward resilient 3D representations, equipping intelligent systems to perceive the physical world with unprecedented fidelity.

\bibliographystyle{splncs04}
\bibliography{reference}

\end{document}